\pdfoutput=1
\documentclass{article}

\PassOptionsToPackage{numbers, compress}{natbib}
\usepackage[preprint]{neurips_2026}
\usepackage[utf8]{inputenc}
\usepackage[T1]{fontenc}
\usepackage[hyphens]{url}
\usepackage{hyperref}
\hypersetup{hidelinks}
\usepackage{booktabs}
\usepackage{caption}
\usepackage{amsmath,amssymb,amsthm}
\usepackage{nicefrac}
\usepackage{microtype}
\usepackage[table]{xcolor}
\usepackage{graphicx}
\usepackage{wrapfig}
\usepackage{needspace}
\usepackage{pgfplots}
\usepgfplotslibrary{groupplots}
\usetikzlibrary{decorations.pathreplacing}
\pgfplotsset{compat=1.18}

\definecolor{best}{HTML}{DCE9F8}
\definecolor{outSolved}{HTML}{2A78D6}
\definecolor{outInvalid}{HTML}{EB6834}
\definecolor{outMalformed}{HTML}{6250D6}
\definecolor{domBlocksworld}{HTML}{2A78D6}
\definecolor{domChildsnack}{HTML}{EB6834}
\definecolor{domFerry}{HTML}{1BAF7A}
\definecolor{domFloortile}{HTML}{EDA100}
\definecolor{domMiconic}{HTML}{E87BA4}
\definecolor{domSatellite}{HTML}{008300}
\definecolor{domSpanner}{HTML}{6250D6}
\definecolor{domTransport}{HTML}{E34948}
\definecolor{modelBase}{HTML}{6250D6}
\definecolor{modelSpec}{HTML}{EB6834}
\definecolor{modelDist}{HTML}{1BAF7A}
\definecolor{modelGen}{HTML}{2A78D6}
\definecolor{genLine}{HTML}{1A1A1A}
\pgfplotsset{
  dom Blocksworld/.style={color=domBlocksworld, mark=square*, mark options={solid, fill=domBlocksworld}},
  dom Childsnack/.style={color=domChildsnack, mark=triangle*, mark options={solid, fill=domChildsnack}},
  dom Ferry/.style={color=domFerry, mark=*, mark options={solid, fill=domFerry}},
  dom Floortile/.style={color=domFloortile, mark=diamond*, mark options={solid, fill=domFloortile}},
  dom Miconic/.style={color=domMiconic, mark=pentagon*, mark options={solid, fill=domMiconic}},
  dom Satellite/.style={color=domSatellite, mark=otimes*, mark options={solid, fill=domSatellite}},
  dom Spanner/.style={color=domSpanner, mark=star, mark options={solid, fill=domSpanner}},
  dom Transport/.style={color=domTransport, mark=x, mark options={solid, fill=domTransport}},
}

\newcommand{\pctInGRPO}{79\%}

\newcommand{\pctOutGRPO}{23\%}

\newcommand{\pctAllBase}{15\%}
\newcommand{\pctAllGRPO}{51\%}

\newcommand{\pctAllGen}{64\%}

\newcommand{\pctInGen}{82\%}
\newcommand{\pctOutGen}{47\%}

\newcommand{\flopsGenRatio}{50\%}
\newcommand{\flopsGenTotal}{5.57}
\newcommand{\flopsSpecTotal}{3.71}

\newcommand{\pctUnseenPassGen}{26\%}

\newcommand{\pctUnseenPassOracle}{20\%}

\newcommand{\pctAllIso}{56\%}

\newcommand{\pctInIso}{83\%}

\newcommand{\pctOutIso}{28\%}

\newcommand{\flopsIsoDiff}{6.5\%}

\newcommand{\pctTeachOut}{28\%}

\newcommand{\pctDistOut}{34\%}

\newcommand{\flopsDistShare}{16\%}

\newcommand{\pctOutUpd}{23\%}

\newcommand{\flopsUpdTotal}{3.04}

\newcommand{\pctInLama}{92\%}
\newcommand{\pctOutLama}{63\%}

\newcommand{\winDistIsoOod}{63}
\newcommand{\lossDistIsoOod}{39}

\newcommand{\mWinGenExpOod}{96}
\newcommand{\mLossGenExpOod}{16}
\newcommand{\mWinGenBaseOod}{143}
\newcommand{\mLossGenBaseOod}{0}

\newcommand{\mPctInGRPO}{64\%}
\newcommand{\mPctInGen}{84\%}

\newcommand{\mPctOutGRPO}{22\%}
\newcommand{\mPctOutGen}{40\%}

\newcommand{\mPctAllBase}{10\%}
\newcommand{\mPctAllGRPO}{43\%}
\newcommand{\mPctAllGen}{62\%}

\newcommand{\mPctAllPassGRPO}{51\%}
\newcommand{\mPctAllPassGen}{74\%}
\newcommand{\mPctAllGenEpTen}{50\%}

\newcommand{\mPctUnseenPassOracle}{15\%}

\newcommand{\mPctUnseenPassGen}{18\%}
\newcommand{\mFlopsGenTotal}{5.07}
\newcommand{\mFlopsSpecTotal}{5.73}
\newcommand{\mFlopsSavePct}{11.5\%}

\newcommand{\val}{\textsc{VAL}}
\newcommand{\avgk}{avg@3}
\newcommand{\passk}{pass@3}
\newcommand{\mBase}{\textsc{Base}}
\newcommand{\mExp}{\textsc{Exp}}
\newcommand{\mExpIso}{\textsc{Exp+}}
\newcommand{\mExpUpd}{\textsc{ExpUpd}}
\newcommand{\mDist}{\textsc{Dist}}
\newcommand{\mGen}{\textsc{Gen}}

\title{Experts, Generalists, or Distillation?\\Reinforcement Learning Post-Training\\Recipes for Planning}

\author{
  Augusto B.\ Corr\^ea\\
  OATML, University of Oxford
  \And
  Luckeciano C.\ Melo\\
  OATML, University of Oxford
  \AND
  Andr\'e G. Pereira\\
  Federal University of Rio Grande do Sul
  \And
  Levi H. S.\ Lelis\\
  Department of Computing Science\\
  University of Alberta\\
  Alberta Machine Intelligence Institute (Amii)
}

\begin{document}
\maketitle

\begin{abstract}
Large language models (LLMs) have recently improved in their planning
capabilities. The biggest improvements have occurred since reasoning models came
into play.  However, the reason for this improvement is not fully
understood. Training recipes used for frontier models are rarely available to
the public, and their data mixtures are often kept secret.  In this paper, we
present empirical results with open-weight models to better understand how LLMs
can improve their planning capabilities. We focus on reinforcement learning (RL)
post-training, the training stage most frequently credited with improvements in
reasoning tasks for LLMs.  We study three different recipes for RL
post-training.  First, we study its use for training expert models, where one
model is trained for a single domain. This is analogous to the most common
approaches in planning, where we try to learn a heuristic function, a policy, or
another source of knowledge targeted to a single domain.  Second, we analyze the
possibilities of training generalist models that are trained over multiple
domains at once. This is akin to post-training recipes like the ones used by
DeepSeek-R1.  Lastly, we study the recent multi-teacher on-policy distillation
(MOPD) approaches. The idea is to combine the two previous approaches: we first
train expert domain models and then we distill these models into a single
generalist model.  We run an empirical study of these three recipes on domains
of the IPC 2023 Learning Track using two open-weight models, Gemma 4 E4B and
Ministral 3 3B Reasoning. In our results, both the generalist and the distilled
models outperform the experts across all tested comparisons, including when
normalizing for compute and the number of training updates. Between the two,
MOPD offers a low-cost way to unify existing experts while preserving shorter
reasoning traces, while joint RL post-training generalizes further, especially
on larger tasks and fresh unseen domains.

\end{abstract}

\section{Introduction}

Large language models (LLMs) have become much better at planning. Early models
rarely produced executable plans for simple PDDL tasks
\citep{valmeekam-et-al-neurips2023,kambhampati-et-al-icml2024}, while recent
frontier models rival state-of-the-art classical planners
\citep{correa-et-al-arxiv2025}. Because the training pipelines and weights of
frontier models are not public, understanding how post-training improves LLM
planning requires controlled training experiments.

Earlier studies that trained LLMs to plan found that most gains vanish on
larger tasks and unseen domains
\citep{huang-et-al-icaps2025,belcamino-et-al-arxiv2026}. Prior work has trained
models from scratch on classical-planner plans \citep{rossetti-et-al-icaps2024},
fine-tuned pretrained LLMs on planner plans
\citep{bohnet-et-al-arxiv2024,huang-et-al-icaps2025}, shaped RL rewards with a
reference plan \citep{huang-et-al-icaps2025}, or trained on error explanations
\citep{verma-et-al-arxiv2025}; where evaluated beyond the training distribution,
these models solve tasks resembling their training sets yet fail on longer plans
and solve 0\% of unseen-domain tasks.

In this paper, we study how standard \emph{reinforcement learning} (RL)
\emph{post-training recipes} impact the planning performance of LLMs. RL
post-training is often credited for the improvements in reasoning capabilities
of LLMs \cite{deepseek-arxiv2025}. The question we aim to answer is:
\emph{how do recent popular RL post-training recipes impact the planning performance of LLMs?}

We use online RL via \emph{group relative policy optimization}
\citep[GRPO;][]{shao-et-al-arxiv2024,deepseek-arxiv2025}, sampling multiple
completions per task, scoring each with a binary reward from a plan validator,
and updating after every batch. We study how three different recipes perform in
a common planning scenario: given a fixed pool of training tasks (e.g., as in
the IPC Learning Track), we need to learn a model that performs well on a
held-out test set.

The first recipe trains one \emph{expert model} per domain (\mExp{}), reflecting
standard per-domain practice in learning for planning (all four IPC Learning
Tracks, in 2008, 2011, 2014, and 2023, train per domain)
\citep{yoon-et-al-jmlr2008,toyer-et-al-jair2020,stahlberg-et-al-icaps2022,chen-et-al-icaps2024,rossetti-et-al-icaps2024,bai-et-al-icaps2025}.

The second recipe trains a single \emph{generalist model} (\mGen{}) jointly
across all given domains, reflecting the unified multi-domain RL paradigm of
reasoning models such as DeepSeek-R1 \citep{deepseek-arxiv2025} as well as
domain-independent learned heuristics in planning \citep{shen-et-al-icaps2020}.

The third follows the specialize-then-distill workflow adopted in recent
post-training pipelines such as Qwen3 \citep{qwen3-tr}, DeepSeek-V3.2
\citep{deepseek-v3.2}, MiMo-V2-Flash \citep{xiaomi-arxiv2026}, and Kimi K3
\citep{kimi-k3}. In this recipe, we first train experts and then consolidate
them into one student (\mDist{}) via \emph{multi-teacher on-policy distillation}
\citep[MOPD;][]{xiaomi-arxiv2026}.

To answer our question, we evaluate two open-weight reasoning models from
different families -- Gemma 4 E4B \citep{gemma4-tr} and Ministral 3 3B Reasoning
\citep{ministral3-tr} -- using the aforementioned recipes. Across both model
families, \mGen{} matches or surpasses \mExp{} in-distribution, roughly doubles
out-of-distribution performance on tasks larger than any training task, and
transfers better to unseen domains. On Gemma 4 E4B, this advantage persists when
we match the experts to the generalist in training compute (i.e., FLOPs) or number
of optimizer updates, while \mDist{} recovers roughly half of the
out-of-distribution gap between the experts and \mGen{} using only teacher
supervision. Overall, MOPD provides a low-cost way to unify existing experts
with shorter traces, while joint RL generalizes further when training from scratch.

The goal of our paper is to \emph{understand how these three recipes differ in
generalization, transfer, training dynamics, and planning capabilities}. Our
objective is \emph{not} to advocate for one specific recipe, but rather to
contextualize the impact of these recipes in planning.
Our results clarify two aspects of RL post-training for planning: binary-reward
GRPO extends LLM planning well beyond training sizes across model families, and
how we combine domains during post-training shapes generalization, trace
length, and transfer in distinct ways.

\section{Classical Planning}

\emph{Classical planning} asks for a sequence of deterministic actions, a
\emph{plan}, that transforms a given initial state into a state that satisfies a
goal, in a fully observable and discrete environment with a single
agent. Planning tasks are commonly described in the Planning Domain Definition
Language (PDDL) \citep{mcdermott-et-al-tr1998,haslum-et-al-2019}. We assume
familiarity with classical planning and only introduce the basic vocabulary.

A \emph{planning task} is defined by a set of \emph{action schemas}, a set of
\emph{objects}, a set of \emph{predicates}, an \emph{initial state}, and a
\emph{goal}. Predicates instantiated with concrete objects form \emph{ground
atoms}, and a \emph{state} is the set of ground atoms that are true in
it. Action schemas have parameters, preconditions, and effects.  A ground action
is \emph{applicable} in a state if its preconditions hold in that state, and
applying it adds and removes the ground atoms listed in its effects. The initial
state and the goal are also sets of ground atoms. A plan is \emph{valid} if each
of its actions is applicable in the state reached by the actions before it and
the last state satisfies the goal. We consider \emph{satisficing planning},
where any valid plan is acceptable, regardless of its length.

PDDL splits the \emph{domain}, which includes the predicates and the action
schemas, from the \emph{task}, which includes the objects, the initial state, and
the goal; the two are usually stored in separate files. All tasks of a domain
share its predicates and action schemas but differ in their objects, initial
state, and goal, so a domain describes a family of tasks with varying numbers
of objects (and thus state-space sizes). The Learning Track of the
International Planning Competition (IPC) 2023 tests whether a planner can learn
from a set of small training tasks in a domain and generalize to held-out test
tasks, many of which contain more objects than any training task
\citep{taitler-et-al-aimag2024}.

Our training domains use the STRIPS fragment of PDDL
\citep{fikes-nilsson-aij1971}, in which preconditions and goals are sets of
atoms that must be true, and effects are sets of atoms. Two of the unseen
domains in our experiments go beyond STRIPS. They use negative conditions, which
require a ground atom to be false; quantified goals, which require a
condition to hold for all objects of a certain set \citep{pednault-kr1989}; and
derived predicates, whose truth is not set by actions but inferred from
other ground atoms by rules
\citep{thiebaux-et-al-aij2005,hoffmann-edelkamp-jair2005}.

\section{RL Post-Training with GRPO}

We post-train an LLM with GRPO and a binary reward from a plan validator.

The prompt $x$ contains the domain and problem files and asks for a complete
valid plan. The model answers with a completion $y$: a reasoning trace followed
by a plan. We extract the plan from the text after the reasoning trace, check
it with a plan validator, and define the reward
\begin{equation}
  r(x, y) =
  \begin{cases}
    1 & \text{if the plan in $y$ is valid for task $x$,}\\
    0 & \text{otherwise.}
  \end{cases}
  \label{eq:reward}
\end{equation}
Every failure scores 0, whether the plan is missing, malformed, inapplicable,
or misses the goal. The reward gives no partial credit and ignores plan length.

For each prompt $x$ in a batch, GRPO samples $G$ completions $y_1, \dots, y_G$
from the current model $\pi_\theta$, scores them with $r_i = r(x, y_i)$, and
gives each completion the advantage\footnote{In the implementation, whenever all
$r_1, \ldots, r_G$ are equal, and thus $\operatorname{std}(r_1, \dots, r_G) =
0$, we add a small $\varepsilon \ll 1$ to the denominator to avoid the division by
$0$. In this case, $A_i = \nicefrac{0}{\varepsilon} = 0$.}
\begin{equation}
  A_i = \frac{r_i - \operatorname{mean}(r_1, \dots, r_G)}
             {\operatorname{std}(r_1, \dots, r_G)} .
  \label{eq:advantage}
\end{equation}
Following \citet{yu-et-al-arxiv2025}, we use a token-level loss without a KL
penalty toward the base model and take a single gradient step per sampled batch,
yielding the update
\begin{equation}
  \nabla_\theta J(\theta) = \frac{1}{T} \sum_{x} \sum_{i=1}^{G} A_i
  \sum_{t} \nabla_\theta \log \pi_\theta(y_{i,t} \mid x, y_{i,<t}),
  \label{eq:gradient}
\end{equation}
where $T$ is the number of completion tokens in the batch.

In a group with both valid and invalid plans, valid completions get a positive
advantage and become more likely, and invalid ones become less likely. If all
$G$ completions get the same reward, every advantage is zero and the prompt
contributes nothing. A task therefore drives learning only while the model
solves it in some, but not all, of its attempts. We call such groups
\emph{mixed}. So GRPO with a binary validator reward \emph{can improve a model
only if the model already solves some training tasks some of the time}, and it
improves on the other tasks only if what it learns from the first ones carries
over to them.

\section{Post-Training Recipes}
\label{sec:method}

We now detail the three studied RL post-training recipes. All three start from
the same base reasoning model and the same pool of PDDL training tasks across
multiple domains, differing only in whether domains are trained separately,
jointly, or combined through distillation.

\subsection{Expert Models (\mExp{})}

The first recipe trains \emph{one model per domain} using GRPO on the tasks of
that domain alone. This model is called an \emph{expert} model. This follows the
standard setup in learning for planning, where heuristics, policies, or
macro-actions are learned separately for each domain
\citep{botea-et-al-jair2005,yoon-et-al-jmlr2008,srivastava-et-al-aij2011,frances-et-al-aaai2021,segovia-et-al-icaps2021,stahlberg-et-al-icaps2022,drexler-et-al-icaps2022,gehring-et-al-icaps2022,chen-et-al-icaps2024,bai-et-al-icaps2025}.

Training one model per domain avoids interference between unrelated domains and
potentially lets each model adapt to reasoning patterns that work best for its
domain. Experts are also modular: each domain is trained independently, and
adding or updating a domain requires changing only that model. In practice,
however, LLM providers rarely use this approach because deploying, serving, and
routing across separate models adds operational complexity, so frontier labs
release specialized expert models only occasionally. From a learning standpoint,
an open question is whether specializing to one domain narrows what the model
learns, limiting generalization to larger tasks or unseen domains.

\subsection{Generalist Model (\mGen{})}

The second recipe trains \emph{a single model on the union of all domains at
once}. We call this model a \emph{generalist model}. This mirrors standard RL
post-training for reasoning LLMs such as DeepSeek-R1 \citep{deepseek-arxiv2025},
where diverse verifiable tasks are pooled in a single RL post-training run. In
classical planning, attempts to learn domain-independent heuristics across
domains have seen limited success compared to per-domain and hand-crafted
heuristics \citep{shen-et-al-icaps2020}, making it an open question whether
multi-domain training helps LLM planners.

Pooling domains exposes one model to far more training tasks, all written in
PDDL. So sharing basic skills -- such as reading action schemas, tracking ground
atoms, or checking preconditions -- can be learned jointly. Prior work on
multi-domain RL for LLM reasoning reports mixed results, with cross-domain
training helping on some task mixes and hurting on others
\citep{cheng-et-al-arxiv2025,li-et-al-arxiv2025}. In our setup, every batch
mixes prompts from different domains, while Equation~\ref{eq:advantage} still
normalizes rewards within each prompt's own group, so each completion is
compared only against other attempts on the same task.

\subsection{Distilled Generalist (\mDist{})}

The third recipe combines the first two: we train per-domain experts with RL
first and then \emph{consolidate them into a single generalist via multi-teacher
on-policy distillation} \citep[MOPD;][]{xiaomi-arxiv2026}. We refer to this
model as the \emph{distilled generalist}. Variants of this
specialize-then-distill pipeline have become common in recent open-weight
models, including strong-to-weak on-policy distillation in Qwen3
\citep{qwen3-tr}, specialist distillation in DeepSeek-V3.2
\citep{deepseek-v3.2}, and MOPD in MiMo-V2-Flash \citep{xiaomi-arxiv2026} and
Kimi K3 \citep{kimi-k3}. The general idea also relates to multi-task policy
distillation in reinforcement learning
\citep{rusu-et-al-iclr2016,clark-et-al-acl2019}.

Intuitively, the difference between standard supervised distillation and
on-policy distillation is like coaching in sports. Usual supervised training
methods ask a student to imitate every move of the teacher: once the student
makes a small mistake on its own, it lands in situations the teacher never
demonstrated. On the flip side, on-policy distillation instead lets the student
play out its own attempt while the teacher gives feedback at each step on what
it would have done differently \citep{agarwal-et-al-iclr2024}.

Formally, in MOPD the student $\pi_\theta$ samples completions for prompts
across all domains, and the expert $\pi_{d(x)}$ for prompt $x$'s domain $d(x)$
scores every token along that rollout. Following prior work on on-policy
distillation \citep{agarwal-et-al-iclr2024,xiaomi-arxiv2026}, the student
minimizes the reverse KL divergence,
\begin{equation}
  L(\theta) = \sum_{x} \sum_{t}
  \mathrm{KL}\bigl(\pi_\theta(\cdot \mid x, y_{<t}) \,\big\|\,
  \pi_{d(x)}(\cdot \mid x, y_{<t})\bigr) .
  \label{eq:distill}
\end{equation}
Like GRPO, MOPD trains on-policy on the student's rollouts, but it gives dense
token-level feedback without needing mixed groups or a validator reward.
Comparing \mDist{} against \mExp{} and \mGen{} also helps separating two
effects: consolidating multiple domains into a single model, and training that
single model jointly with RL.

\Needspace{20\baselineskip}
\section{Experimental Results}

\input{generated/fig-sizes}

We evaluate the three recipes on eight of the ten domains from the IPC 2023
Learning Track \citep{taitler-et-al-aimag2024,seipp-et-al-git2023}.\footnote{We
exclude Rovers and Sokoban because many of their tasks yield prompts that exceed
the models' token limits.}
We keep the competition splits unchanged: for each domain, we train on its 89
to 99 training tasks and test on its 30 ``easy'' and 30 ``medium'' test tasks. We leave
out the 30 ``hard'' test tasks because their prompts and required plans exceed the
context window. No test task is a textual duplicate of a training task.

We measure task size by the number of objects of the main goal type, such as
blocks in Blocksworld or cars in Ferry. Figure~\ref{fig:sizes} shows the
distribution for the different sets.

Every task in the ``easy'' set falls within the training size range for every
object type. We refer to these as \emph{in-distribution}. Every task in the
``medium'' set has more objects of at least one type than any training task.
We refer to these as \emph{out-of-distribution}. Both test sets are held out.

We run our study on two open-weight reasoning models from different families:
\begin{itemize}
\item Gemma 4 E4B \citep{gemma4-tr}, with 4.5B effective parameters (8B total); and
\item Ministral 3 3B Reasoning
\citep{ministral3-tr}, with 3.4B language parameters (3.8B total).
\end{itemize}
To remove clutter from the text, we refer to them simply as \emph{Gemma} and \emph{Ministral}
in the rest of the section.

All trained models use rank-16 LoRA adapters \citep{hu-et-al-iclr2022} on top of
the base model. Each expert model trains for 20 epochs on its domain's 89 to 99
tasks with 11 to 14 prompts per update (depending on the number of training
tasks). The generalist model trains for 20 epochs on all 779 tasks, shuffling
domains together in every batch.

For each prompt, we sample $G = 8$ completions with the model's reasoning mode
enabled (generating a chain-of-thought before the plan) at sampling temperature
1.0 and a 16\,384-token limit. All runs use standard GRPO hyperparameters
(Table~\ref{tab:hyper} in the appendix), with no curriculum or task filtering,
using TRL \citep{vonwerra-et-al-git2020} and vLLM \citep{kwon-et-al-sosp2023}.
On 8 H100 GPUs, each Gemma expert takes 2.5 to 18.4 hours (76 hours total) and
the generalist model takes 166 hours. Ministral runtimes are similar, and we
compare compute in FLOPs rather than wall-clock time (details in the appendix).

For each test task, we sample three completions at temperature 1.0, capped at
16\,384 tokens in-distribution (matching training) and 32\,768 tokens
out-of-distribution. We report \avgk{} (mean fraction of valid plans over three
samples) unless noted otherwise, and \passk{} (fraction solved in at least one
sample). We run the main experiments with the same prompts, validator reward,
and GRPO settings, and focus our budget-control and distillation experiments on
Gemma. Other setup details (e.g., prompt, specific libraries) can be found in
the appendix. All evaluation settings were fixed before training.

In the rest of this section, we use the following names to simplify the prose:
\begin{itemize}
\item \mBase{} denotes the base model (before any post-training from our side),
\item \mExp{} denotes the eight 20-epoch domain experts, and
\item \mGen{} denotes the 20-epoch jointly trained generalist.
\end{itemize}

\subsection{How Far Can a Generalist Model Get?}

We first analyze how well a generalist model performs in comparison to expert
ones. Table~\ref{tab:split} compares \mBase{}, \mExp{}, and \mGen{} across all
eight domains in \avgk{} (\passk{} in Table~\ref{tab:split-pass} in the
appendix), and Figure~\ref{fig:epochs} tracks performance across training epochs
on Gemma. Pooling the training domains into a single generalist improves over
per-domain experts on both model families while requiring only one deployed model
instead of eight. Across all 480 test tasks, \mGen{} raises performance from
\pctAllBase{} (\mBase{}) and \pctAllGRPO{} (\mExp{}) to \pctAllGen{} on Gemma,
and from \mPctAllBase{} and \mPctAllGRPO{} to \mPctAllGen{} on Ministral. As
Figure~\ref{fig:epochs} shows, \mGen{} also improves faster per epoch and stays
ahead of \mExp{} at every evaluated checkpoint on Gemma, so early stopping of
the experts does not close the gap. On Ministral, intermediate checkpoints
similarly show \mGen{} passing the 20-epoch experts after only 10 epochs.

\begin{table*}[t]
\centering
\small
\setlength{\tabcolsep}{3.4pt}
\begin{tabular}{@{}l rrr rrr @{\hspace{14pt}} rrr rrr@{}}
\toprule
& \multicolumn{6}{c@{\hspace{14pt}}}{Gemma 4 E4B} & \multicolumn{6}{c@{}}{Ministral 3 3B Reasoning}\\
\cmidrule(lr{14pt}){2-7}\cmidrule(l){8-13}
& \multicolumn{3}{c}{In-distribution} & \multicolumn{3}{c@{\hspace{14pt}}}{Out-of-distribution} & \multicolumn{3}{c}{In-distribution} & \multicolumn{3}{c@{}}{Out-of-distribution}\\
\cmidrule(lr){2-4}\cmidrule(lr{14pt}){5-7}\cmidrule(lr){8-10}\cmidrule(l){11-13}
Domain & \mBase{} & \mExp{} & \mGen{} & \mBase{} & \mExp{} & \mGen{} & \mBase{} & \mExp{} & \mGen{} & \mBase{} & \mExp{} & \mGen{}\\
\midrule
Blocksworld & 7 & 94 & \cellcolor{best}\textbf{99} & 0 & 4 & \cellcolor{best}\textbf{36} & 0 & 3 & \cellcolor{best}\textbf{88} & 0 & 0 & \cellcolor{best}\textbf{8} \\
Childsnack & 50 & 93 & \cellcolor{best}\textbf{96} & 9 & 37 & \cellcolor{best}\textbf{56} & 28 & \cellcolor{best}\textbf{98} & 96 & 0 & 18 & \cellcolor{best}\textbf{39} \\
Ferry & 47 & \cellcolor{best}\textbf{99} & 97 & 4 & 62 & \cellcolor{best}\textbf{76} & 37 & \cellcolor{best}\textbf{98} & 97 & 2 & 53 & \cellcolor{best}\textbf{71} \\
Floortile & 0 & 0 & 0 & 0 & 0 & 0 & 0 & 0 & \cellcolor{best}\textbf{7} & 0 & 0 & 0 \\
Miconic & 81 & \cellcolor{best}\textbf{98} & \cellcolor{best}\textbf{98} & 0 & 9 & \cellcolor{best}\textbf{73} & 39 & \cellcolor{best}\textbf{98} & \cellcolor{best}\textbf{98} & 1 & 56 & \cellcolor{best}\textbf{74} \\
Satellite & 20 & 67 & \cellcolor{best}\textbf{74} & 4 & 8 & \cellcolor{best}\textbf{13} & 20 & 48 & \cellcolor{best}\textbf{98} & 2 & 3 & \cellcolor{best}\textbf{44} \\
Spanner & 16 & \cellcolor{best}\textbf{99} & 93 & 0 & 37 & \cellcolor{best}\textbf{83} & 18 & 99 & \cellcolor{best}\textbf{100} & 0 & 37 & \cellcolor{best}\textbf{61} \\
Transport & 3 & 84 & \cellcolor{best}\textbf{97} & 0 & 27 & \cellcolor{best}\textbf{37} & 9 & 68 & \cellcolor{best}\textbf{91} & 0 & 9 & \cellcolor{best}\textbf{24} \\
\midrule
All domains & 28 & 79 & \cellcolor{best}\textbf{82} & 2 & 23 & \cellcolor{best}\textbf{47} & 19 & 64 & \cellcolor{best}\textbf{84} & 1 & 22 & \cellcolor{best}\textbf{40} \\
\bottomrule
\end{tabular}
\caption{Share of test tasks solved (\avgk{}, in percent) per domain and
test set: 30 tasks per domain and set, for the base model (\mBase{}), domain
experts (\mExp{}), and jointly trained generalist (\mGen{}), each trained for
20 epochs of GRPO on the same tasks. Bold and shaded: best model in each group.}
\label{tab:split}
\end{table*}

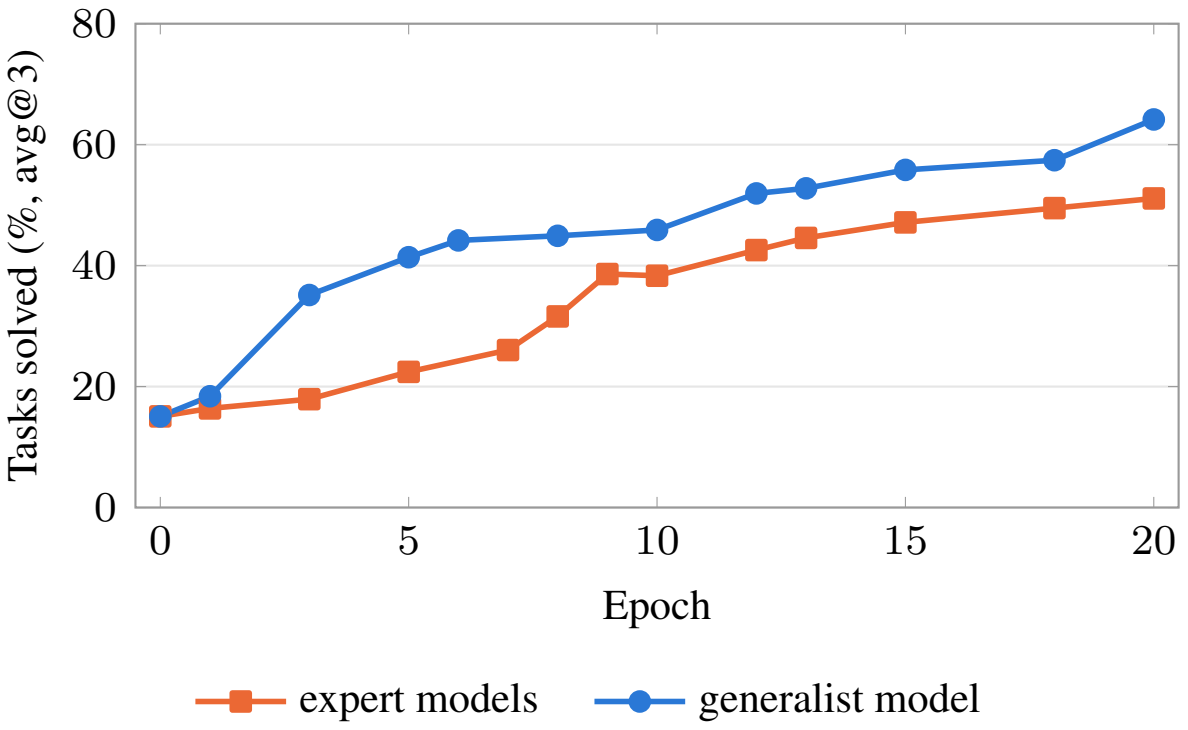
\begin{figure}[t]
\centering
\begin{tikzpicture}
\begin{axis}[
  scale only axis, width=6.9cm, height=3.2cm,
  xmin=-0.5, xmax=20.5, xtick={0,5,10,15,20}, xlabel={Epoch},
  ymin=0, ymax=80, ytick={0,20,...,80}, ylabel={Tasks solved (\%, \avgk{})},
  tick label style={font=\footnotesize},
  xlabel style={font=\footnotesize}, ylabel style={font=\footnotesize}, ylabel shift=-2pt,
  major tick length=2pt, tick style={black!40}, axis line style={black!40},
  ymajorgrids, grid style={black!10},
  every axis plot/.append style={line width=1.05pt, line join=round},
  legend to name=epochslegend, legend columns=2,
  legend style={draw=none, font=\footnotesize, /tikz/every even column/.append style={column sep=8pt}},
]
\addplot[modelSpec, mark=square*, mark size=1.6pt] coordinates {(0,15.07) (1,16.39) (3,17.92) (5,22.43) (7,26.04) (8,31.60) (9,38.61) (10,38.33) (12,42.57) (13,44.58) (15,47.15) (18,49.51) (20,51.11)};
\addlegendentry{expert models}
\addplot[modelGen, mark=*, mark size=1.6pt] coordinates {(0,15.07) (1,18.40) (3,35.14) (5,41.39) (6,44.17) (8,44.93) (10,45.90) (12,51.94) (13,52.78) (15,55.83) (18,57.43) (20,64.17)};
\addlegendentry{generalist model}
\end{axis}
\end{tikzpicture}\\[2pt]
\ref{epochslegend}
\caption{Share of the 480 test tasks solved on Gemma 4 E4B by the eight
expert models (\mExp{}) and by the generalist (\mGen{}) across training epochs.}
\label{fig:epochs}
\end{figure}

\paragraph{In-distribution performance and training dynamics.}
Figure~\ref{fig:training} shows the training curves on Gemma. Training
follows the mixed-group dynamic of Equation~\ref{eq:gradient}, and we observe
three distinct training behaviors across domains depending on how many tasks the
base model initially solves.

In Childsnack, Ferry, and Miconic, \mBase{} already solves nearly every training
task in at least one rollout, so reward climbs smoothly until mixed groups
vanish.

In Blocksworld, Satellite, Spanner, and Transport, initial coverage is
partial (18\% to 47\%), so training sits on plateaus until rare valid rollouts
improve performance.

Floortile illustrates a failure case in which cross-domain transfer cannot
overcome near-zero initial performance. This is a known limitation of RL
post-training methods, where a domain with near-zero base performance never
improves; common post-training pipelines therefore run a supervised fine-tuning
stage before RL to kickstart such capabilities \citep{lambert-et-al-arxiv2024}.

\input{generated/fig-training}

The generalist training can also create temporary negative interference. In Spanner
(Figure~\ref{fig:training}), \mExp{}'s training reward increases rapidly around
epoch 8 alongside shorter reasoning rollouts (dropping from 2.4k to 1.6k
tokens). Under \mGen{}, by contrast, completion lengths increase across all
domains during epochs 1 to 6, and Spanner's reward stays flat until epochs 19
and 20, when it rises sharply and solves every test task in
\passk{}.\footnote{We have repeated all the training recipes with different
seeds, and the expert model seems to consistently learn faster in Spanner.}

In-distribution performance also depends on the base model's starting
performance (Table~\ref{tab:split}). On Gemma, \mExp{} already matches \mGen{}
in-distribution (\pctInGRPO{} vs.\ \pctInGen{}). On Ministral, the weaker base
model leaves \mExp{} stalled in Blocksworld and Satellite, while \mGen{} learns
planning skills from easier domains, raising training reward to 0.85 and 0.98
compared to 0.10 and 0.52 for \mExp{} and lifting overall in-distribution
performance from \mPctInGRPO{} to \mPctInGen{}.

\paragraph{Out-of-distribution generalization.}
The main difference in performance between the two recipes is on
out-of-distribution tasks. Here, the experts' performance degrades on tasks
larger than the training range much more quickly than the generalist's
(Table~\ref{tab:split}). Both base models solve almost no out-of-distribution
tasks. Although \mExp{} solves some tasks beyond the training range in several
domains, it fails on domains it mastered in-distribution: on Gemma, the
Blocksworld and Miconic experts solve nearly every in-distribution task yet
rarely succeed out-of-distribution, mainly through inapplicable actions and
malformed arguments as plan lengths grow (Figure~\ref{fig:outcomes} in the
appendix). \mGen{} generalizes much better, doubling out-of-distribution
performance on Gemma (\pctOutGen{} vs.\ \pctOutGRPO{}, accounting for almost all of
its extra solved tasks) and nearly doubling it on Ministral (\mPctOutGen{}
vs.\ \mPctOutGRPO{}). On Ministral, this is not just an effect of rescuing
stalled experts: across the domains where Ministral's \mExp{} saturated
in-distribution (Childsnack, Ferry, Miconic, and Spanner), \mGen{} still solves
more out-of-distribution tasks.

\paragraph{Reasoning traces.}
Inspecting the reasoning traces explains why \mGen{} generalizes further, and
shows that trace length moves in opposite directions across the two model
families. On Gemma, comparing each model's shortest valid completion on test
tasks solved with identical plan lengths shows \mGen{} is longer in every
domain. We observed that the extra tokens go into explicit verification: copying
PDDL action schemas into the reasoning, checking preconditions per action,
pausing to re-check after ``wait'', and simulating the finished plan step by
step.

Interestingly, Gemma's Blocksworld expert already presents these reasoning
patterns. A plausible explanation is that, under the joint training, these
reasoning patterns transfer to domains where isolated experts never developed
them, and once training groups become all-valid, zero advantages exert no
pressure to shorten the traces again.

On Ministral, \mBase{} starts verbose (13k to 16k tokens per rollout), and
\mGen{} actually shortens its completions during training (from 12\,900 tokens
in epoch 1 to 9\,100 in epoch 20) while stalled \mExp{} runs stay near the token
cap. At test time, Ministral's \mGen{} stays shorter than \mExp{} in every
in-distribution domain as well as on out-of-distribution completions in Ferry,
Miconic, and Spanner, while delivering the same out-of-distribution
gains. Longer reasoning alone therefore does not explain \mGen{}'s
generalization. Instead, joint RL appears to elicit more general reasoning
patterns, adding explicit verification to a concise model like Gemma and
trimming rollouts in a verbose model like Ministral.

\subsection{Controlling for Training Budget}
\label{sec:equal-compute}

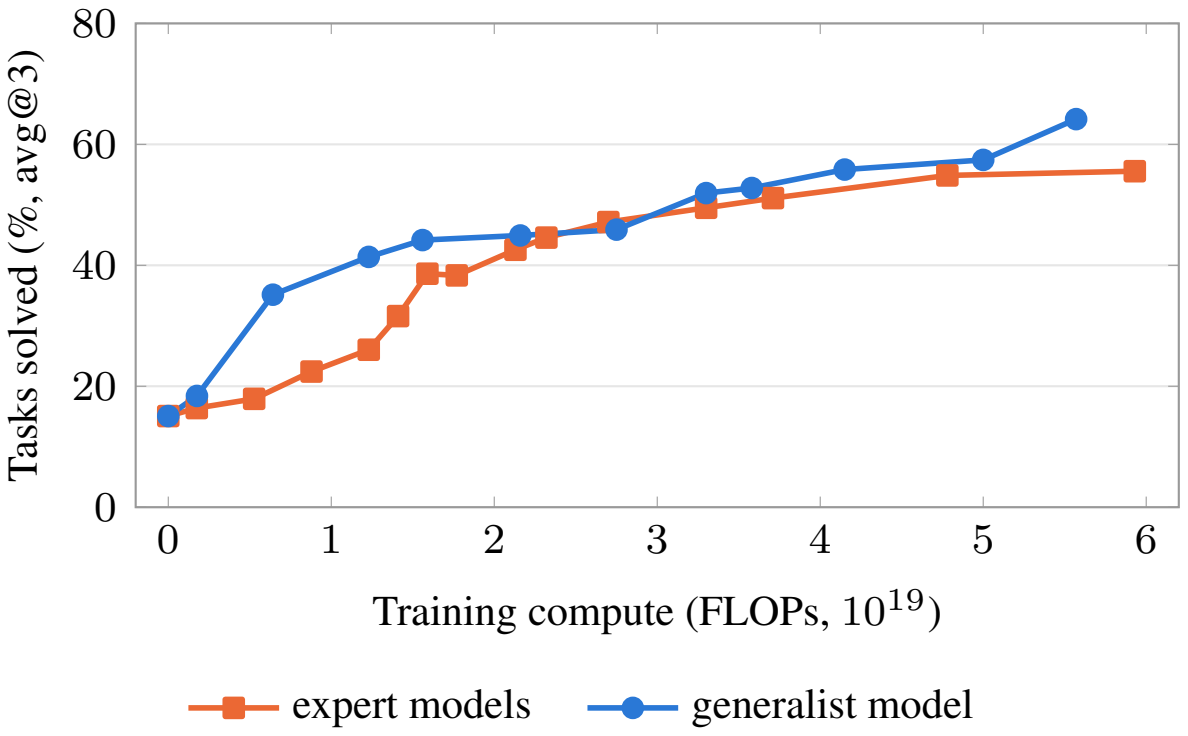
\begin{figure}[t]
\centering
\begin{tikzpicture}
\begin{axis}[
  scale only axis, width=6.9cm, height=3.2cm,
  xmin=-0.2, xmax=6.2, xtick={0,1,2,3,4,5,6}, xlabel={Training compute (FLOPs, $10^{19}$)},
  ymin=0, ymax=80, ytick={0,20,...,80}, ylabel={Tasks solved (\%, \avgk{})},
  tick label style={font=\footnotesize},
  xlabel style={font=\footnotesize}, ylabel style={font=\footnotesize}, ylabel shift=-2pt,
  major tick length=2pt, tick style={black!40}, axis line style={black!40},
  ymajorgrids, grid style={black!10},
  every axis plot/.append style={line width=1.05pt, line join=round},
  legend to name=computelegend, legend columns=2,
  legend style={draw=none, font=\footnotesize, /tikz/every even column/.append style={column sep=8pt}},
]
\addplot[modelSpec, mark=square*, mark size=1.6pt] coordinates {(0,15.07) (0.175,16.39) (0.527,17.92) (0.879,22.43) (1.23,26.04) (1.41,31.60) (1.59,38.61) (1.77,38.33) (2.13,42.57) (2.32,44.58) (2.7,47.15) (3.3,49.51) (3.71,51.11) (4.78,54.86) (5.93,55.56)};
\addlegendentry{expert models}
\addplot[modelGen, mark=*, mark size=1.6pt] coordinates {(0,15.07) (0.176,18.40) (0.642,35.14) (1.23,41.39) (1.56,44.17) (2.16,44.93) (2.75,45.90) (3.3,51.94) (3.58,52.78) (4.15,55.83) (5,57.43) (5.57,64.17)};
\addlegendentry{generalist model}
\end{axis}
\end{tikzpicture}\\[2pt]
\ref{computelegend}
\caption{Share of the 480 test tasks solved on Gemma 4 E4B against
training compute, continuing the experts to 30 epochs (\mExpIso{}) so their
combined compute slightly exceeds \mGen{}'s 20 epochs.}
\label{fig:compute}
\end{figure}
\begin{table}[t]
\centering
\small
\setlength{\tabcolsep}{4.2pt}
\begin{tabular}{@{}l rrrrr@{}}
\toprule
Domain & \mExp{} & \mExpIso{} & \mExpUpd{} & \mDist{} & \mGen{}\\
\midrule
Blocksworld & 49 & 56 & 54 & 53 & \cellcolor{best}\textbf{67} \\
Childsnack & 65 & 67 & 66 & \cellcolor{best}\textbf{78} & 76 \\
Ferry & 81 & 78 & 81 & 84 & \cellcolor{best}\textbf{86} \\
Floortile & 0 & 0 & 0 & 0 & 0 \\
Miconic & 53 & 58 & 52 & 58 & \cellcolor{best}\textbf{86} \\
Satellite & 37 & 47 & 48 & \cellcolor{best}\textbf{49} & 44 \\
Spanner & 68 & 71 & 66 & 83 & \cellcolor{best}\textbf{88} \\
Transport & 56 & \cellcolor{best}\textbf{68} & 55 & 67 & 67 \\
\midrule
In-distribution & 79 & 83 & 82 & \cellcolor{best}\textbf{84} & 82 \\
Out-of-distribution & 23 & 28 & 23 & 34 & \cellcolor{best}\textbf{47} \\
All & 51 & 56 & 53 & 59 & \cellcolor{best}\textbf{64} \\
\bottomrule
\end{tabular}
\caption{Share of test tasks solved (\avgk{}, in percent) on Gemma 4 E4B across
all five post-training configurations: \mExp{} (equal samples), \mExpIso{}
(equal compute), \mExpUpd{} (equal updates), \mDist{} (MOPD from \mExpIso{}),
and \mGen{}. Per-domain rows average the in-distribution and
out-of-distribution sets (60 tasks per domain); the bottom rows split all eight
domains by test set. Bold and shaded: best model.}
\label{tab:distill}
\end{table}

As the length of the completions changes during training, the total compute used
by each method differs.
On Ministral, \mGen{}'s shorter traces mean it uses \mFlopsSavePct{} fewer
training FLOPs than \mExp{} over 20 epochs ($\mFlopsGenTotal{}\cdot 10^{19}$
vs.\ $\mFlopsSpecTotal{}\cdot 10^{19}$ under our token-level estimate, or
$7.25\cdot 10^{19}$ vs.\ $8.38\cdot 10^{19}$, 13.5\% fewer, when including
attention), so extra compute cannot explain its results. On Gemma, by
contrast, \mGen{} averages 7\,900--10\,000 training tokens from epoch 4 onward
against 4\,500--5\,500 for \mExp{}, using \flopsGenRatio{} more FLOPs over
20 epochs. To check whether Gemma's experts simply needed more training, we
continue every Gemma expert for 10 extra epochs (\mExpIso{}), putting their
combined compute \flopsIsoDiff{} above \mGen{} (Table~\ref{tab:budget} in the
appendix).

Figure~\ref{fig:compute} compares \mGen{} and the experts against training
compute on Gemma. Continuing the experts to 30 epochs raises overall performance
from \pctAllGRPO{} to \pctAllIso{}, still below \mGen{}'s \pctAllGen{}. From $2
\cdot 10^{19}$ FLOPs through epoch 18, the two aggregate curves sit close
together, with \mGen{} already solving 57\% of all test tasks against 56\% for
\mExpIso{} while using about 16\% less compute. That overlap reflects Spanner's
delayed rise (Figure~\ref{fig:training}): at epoch 18, \mGen{} is already 10 to
19 percentage points ahead of \mExpIso{} in four domains (Blocksworld,
Childsnack, Ferry, and Miconic) while
still flat in Spanner.

Table~\ref{tab:distill} breaks down the final results by domain across all Gemma
configurations. Continuing training to \mExpIso{} helps only where learning
signal remains: in Satellite and Transport, where expert training rewards were
still climbing (Figure~\ref{fig:training}), \mExpIso{} matches or slightly
surpasses \mGen{}, whereas in Childsnack, Ferry, Miconic, and Spanner, where
rewards were already near 99\% with few mixed groups left by epoch 20, extra
epochs add little after epoch 25. Overall, \mExpIso{} matches \mGen{}
in-distribution (\pctInIso{} vs.\ \pctInGen{}) yet stays well behind
out-of-distribution (\pctOutIso{} vs.\ \pctOutGen{}): once a single-domain
expert saturates its training set, binary-reward GRPO runs out of mixed groups
to push size generalization further.

Even when samples or FLOPs are matched, \mGen{} applies all 1\,400 optimizer
updates to one single model, while each \mExp{} expert receives only 140 to
180 updates. To test whether the number of updates explains the difference on
Gemma, we train each expert with one prompt per update instead of 11 to 14
for 14 epochs (16 in Spanner due to its number of training tasks), denoted
\mExpUpd{}, giving each expert roughly the same number of updates as \mGen{}.

On six domains, \mExpUpd{}'s reward climbs faster than \mExp{}, indicating that
faster initial progress per epoch of \mGen{} comes mainly from taking roughly
eight times as many updates per epoch. On test tasks (Table~\ref{tab:distill}),
however, \mExpUpd{} saturates in-distribution while remaining at \pctOutUpd{}
out-of-distribution, identical to \mExp{} and half of \mGen{}'s \pctOutGen{}, so
frequent updates on one domain appear to reinforce training-size shortcuts
rather than general reasoning patterns. Together, \mExpIso{} and \mExpUpd{}
show that \mGen{}'s stronger generalization comes from pooling the domains'
training sets rather than from samples, FLOPs, or update count.

\subsection{Distilling the Experts}

Distilling the experts into \mDist{} separates two possible sources of \mGen{}'s
behavior: consolidating multiple domains into a single model (\mDist{}
vs.\ \mExpIso{}) versus training that single generalist model jointly with RL
(\mGen{} vs.\ \mDist{}). On Gemma, \mDist{} starts from a fresh LoRA adapter and
distills the seven \mExpIso{} experts that solve test tasks (omitting Floortile,
whose expert solves none) over 682 training tasks for 10 epochs, minimizing
Equation~\ref{eq:distill} over the full vocabulary and adding \flopsDistShare{}
compute without using the validator reward.

Table~\ref{tab:distill} shows the results. Consolidating seven teachers into one
model improves generalization over the teachers themselves. After three epochs,
\mDist{} already matches \mExpIso{}'s overall accuracy. By epoch 10, it matches
\mExpIso{} in-distribution while raising out-of-distribution accuracy from
\pctTeachOut{} to \pctDistOut{}. As \mDist{} never sees the task reward,
this gain indicates that fitting several domain teachers into one shared adapter
acts as a multi-task regularizer \citep{clark-et-al-acl2019}, reducing
overspecific single-domain patterns.

At the same time, \mDist{} recovers only about half of the out-of-distribution
gap between \mExpIso{} and \mGen{}. Because reverse KL pulls the student toward
each teacher's distribution, \mDist{} keeps its teachers' completion length
(10\,300 vs.\ 9\,900 test tokens, compared to 14\,300 for \mGen{}) but also
inherits their failure modes. For instance, the expert \mExpIso{} in Miconic
produced 55 invalid plans (out of 90 samples) on the out-of-distribution tasks
due to inapplicable actions. Using \mDist{}, the number of inapplicable actions
rises to 61, while in \mGen{} it drops sharply to 21.
Across both Miconic and Blocksworld, where \mExpIso{} does not scale
well out-of-distribution, \mDist{} stays close to its teachers
(Table~\ref{tab:distill}).

Per-task pairwise comparisons over the 240 out-of-distribution tasks show that
these aggregate differences hold broadly across tasks. Table~\ref{tab:pairwise}
shows the results for Gemma. In this case, \mDist{} solves strictly more
samples than its teachers \mExpIso{} on \winDistIsoOod{} tasks versus
\lossDistIsoOod{} losses, while \mGen{} is ahead of every other configuration by
factors of three to eight. Ministral shows the same pattern, with \mGen{}
ahead of \mExp{} on \mWinGenExpOod{} tasks against \mLossGenExpOod{}, and ahead
of \mBase{} on \mWinGenBaseOod{} against \mLossGenBaseOod{}.
Consolidating multiple domains into one model thus explains part of the
generalization gain, while joint RL accounts for the rest. In practice, MOPD is
a low-cost way to unify existing experts with shorter traces, whereas joint GRPO
generalizes further when training from scratch.

\subsection{Transfer to Unseen Domains}

To test transfer beyond existing benchmarks, we evaluate all trained models on
five newly created domains designed to differ from all IPC benchmarks (Dyeworks,
Eraseblock, Necklace, Oneway, and Switchgrid; details in the appendix). Each
domain contains 20 tasks ordered by difficulty.
Necklace and Oneway also introduce negative preconditions, quantified goals, and
recursive derived predicates absent from all training domains. This is
extremely adversarial to the LLMs, which were only trained on STRIPS domains. We
sample three completions per task under a 32\,768-token cap and report \passk{}
due to the low base solve rates.

\begin{figure}[t]
\centering
\begin{minipage}[c]{0.50\textwidth}
\centering
\small
\setlength{\tabcolsep}{2.5pt}
\begin{tabular}{@{}l rrrrrr@{}}
\toprule
& \mBase{} & \mExp{} & \mExpIso{} & \mExpUpd{} & \mDist{} & \mGen{}\\
\midrule
\mBase{} & -- & 2 & 0 & 2 & 0 & 0 \\
\mExp{} & \cellcolor{best}\textbf{87} & -- & 26 & 40 & 20 & 15 \\
\mExpIso{} & \cellcolor{best}\textbf{108} & \cellcolor{best}\textbf{58} & -- & \cellcolor{best}\textbf{60} & 39 & 16 \\
\mExpUpd{} & \cellcolor{best}\textbf{88} & \cellcolor{best}\textbf{42} & 31 & -- & 26 & 13 \\
\mDist{} & \cellcolor{best}\textbf{119} & \cellcolor{best}\textbf{72} & \cellcolor{best}\textbf{63} & \cellcolor{best}\textbf{71} & -- & 28 \\
\mGen{} & \cellcolor{best}\textbf{148} & \cellcolor{best}\textbf{113} & \cellcolor{best}\textbf{95} & \cellcolor{best}\textbf{106} & \cellcolor{best}\textbf{80} & -- \\
\bottomrule
\end{tabular}
\end{minipage}\hfill
\begin{minipage}[c]{0.47\textwidth}
\centering
\begin{tikzpicture}
\begin{axis}[
  title={}, title style={font=\small, yshift=-3pt},
  scale only axis, width=3.85cm, height=3.5cm,
  ymin=-0.6, ymax=10.6, y dir=reverse,
  ytick={0,1,2,3,4,5,6,7,8,9,10},
  yticklabels={\mGen{},\mDist{},Transport,Satellite,Blocksworld,Miconic,Ferry,Childsnack,Floortile,Spanner,\mBase{}},
  xmin=0, xmax=30, xtick={0,10,...,30},
  xlabel={Unseen tasks solved (\%, \passk{})},
  clip=false,
  tick label style={font=\scriptsize}, xlabel style={font=\scriptsize},
  yticklabel style={font=\scriptsize},
  major tick length=2pt, tick style={black!40}, axis line style={black!40},
  xmajorgrids, grid style={black!10},
]
\draw[modelBase, densely dotted, line width=0.6pt] (axis cs:7.00,-0.6) -- (axis cs:7.00,10.6);
\addplot[xbar, bar width=5.5pt, bar shift=0pt, draw=none, fill=modelGen] coordinates {(26.00,0)};
\node[anchor=west, font=\tiny, text=black!70, inner sep=1.5pt] at (axis cs:26.00,0) {26};
\addplot[xbar, bar width=5.5pt, bar shift=0pt, draw=none, fill=modelDist] coordinates {(23.00,1)};
\node[anchor=west, font=\tiny, text=black!70, inner sep=1.5pt] at (axis cs:23.00,1) {23};
\addplot[xbar, bar width=5.5pt, bar shift=0pt, draw=none, fill=modelSpec] coordinates {(17.00,2)};
\node[anchor=west, font=\tiny, text=black!70, inner sep=1.5pt] at (axis cs:17.00,2) {17};
\addplot[xbar, bar width=5.5pt, bar shift=0pt, draw=none, fill=modelSpec] coordinates {(15.00,3)};
\node[anchor=west, font=\tiny, text=black!70, inner sep=1.5pt] at (axis cs:15.00,3) {15};
\addplot[xbar, bar width=5.5pt, bar shift=0pt, draw=none, fill=modelSpec] coordinates {(10.00,4)};
\node[anchor=west, font=\tiny, text=black!70, inner sep=1.5pt] at (axis cs:10.00,4) {10};
\addplot[xbar, bar width=5.5pt, bar shift=0pt, draw=none, fill=modelSpec] coordinates {(9.00,5)};
\node[anchor=west, font=\tiny, text=black!70, inner sep=1.5pt] at (axis cs:9.00,5) {9};
\addplot[xbar, bar width=5.5pt, bar shift=0pt, draw=none, fill=modelSpec] coordinates {(7.00,6)};
\node[anchor=west, font=\tiny, text=black!70, inner sep=1.5pt] at (axis cs:7.00,6) {7};
\addplot[xbar, bar width=5.5pt, bar shift=0pt, draw=none, fill=modelSpec] coordinates {(7.00,7)};
\node[anchor=west, font=\tiny, text=black!70, inner sep=1.5pt] at (axis cs:7.00,7) {7};
\addplot[xbar, bar width=5.5pt, bar shift=0pt, draw=none, fill=modelSpec] coordinates {(5.00,8)};
\node[anchor=west, font=\tiny, text=black!70, inner sep=1.5pt] at (axis cs:5.00,8) {5};
\addplot[xbar, bar width=5.5pt, bar shift=0pt, draw=none, fill=modelSpec] coordinates {(4.00,9)};
\node[anchor=west, font=\tiny, text=black!70, inner sep=1.5pt] at (axis cs:4.00,9) {4};
\addplot[xbar, bar width=5.5pt, bar shift=0pt, draw=none, fill=modelBase] coordinates {(7.00,10)};
\node[anchor=west, font=\tiny, text=black!70, inner sep=1.5pt] at (axis cs:7.00,10) {7};
\draw[decorate, decoration={brace, amplitude=3pt, raise=3pt}, black!55, line width=0.6pt] (axis cs:30,1.65) -- (axis cs:30,9.35) node[midway, xshift=9pt, rotate=-90, font=\scriptsize, text=black!75] {expert models};
\end{axis}
\end{tikzpicture}
\end{minipage}\\[4pt]
\begin{minipage}[t]{0.50\textwidth}
\captionof{table}{Per-task pairwise comparison on the 240 out-of-distribution test tasks
of Gemma 4 E4B. Entry $(r, c)$ counts tasks on which row model $r$ produces
strictly more valid plans (out of three samples) than column model $c$. The
winner of each pair is bold and shaded.}
\label{tab:pairwise}
\end{minipage}\hfill
\begin{minipage}[t]{0.47\textwidth}
\captionof{figure}{Share of the 100 tasks of the five unseen
domains solved on Gemma 4 E4B (\passk{}) by \mGen{}, \mDist{}, each individual
\mExp{} expert (named by its training domain), and \mBase{} (dotted line).
Table~\ref{tab:unseen} in the appendix gives per-domain results for both models.}
\label{fig:unseen}
\end{minipage}
\end{figure}

Across both model families, the generalist models perform better in new domains
and PDDL features (Figure~\ref{fig:unseen}; per-domain results for both models
in Table~\ref{tab:unseen} in the appendix). Several \mExp{} experts actually
score below \mBase{}, showing negative transfer from narrow expert training.
\mGen{}, by contrast, outperforms every individual expert and even an
artificial per-domain oracle (i.e., selecting the best expert per domain) on
both models, solving \pctUnseenPassGen{} of tasks on Gemma
(vs.\ \pctUnseenPassOracle{} for the oracle) and \mPctUnseenPassGen{} on
Ministral (vs.\ \mPctUnseenPassOracle{}).

On Gemma, \mDist{} transfers nearly as well overall as \mGen{}, well ahead of
every \mExp{} expert. Interestingly, the two generalists succeed on different
unseen domains (Table~\ref{tab:unseen}): \mDist{} is stronger on the STRIPS
domains Dyeworks and Eraseblock, while \mGen{} is stronger on the ADL domains
with recursive derived predicates, with its largest margin on Oneway on both
Gemma and Ministral. Overall performance remains modest across all
models. Multi-domain training clearly improves transfer over single-domain
experts, though zero-shot planning on unfamiliar domains remains challenging
with small models trained on only eight domains.

\section{Related Work}
\label{sec:related}

\paragraph{Learning for planning.}
Learning has improved classical planners since long before LLMs
\citep{botea-et-al-jair2005,yoon-et-al-jmlr2008,srivastava-et-al-aij2011,frances-et-al-aaai2021,segovia-et-al-icaps2021,stahlberg-et-al-icaps2022,drexler-et-al-icaps2022,gehring-et-al-icaps2022,chen-et-al-icaps2024,bai-et-al-icaps2025}.
Most of these approaches learn one domain at a time, as our expert models do.
A few learn domain-independent heuristics from the tasks of several domains
\citep{shen-et-al-icaps2020}, as our generalist learns from
all training domains at once.

\paragraph{Training LLMs to plan.}
Models trained on classical-planner plans, from scratch
\citep{rossetti-et-al-icaps2024} or by fine-tuning a pretrained LLM
\citep{huang-et-al-icaps2025}, solve most tasks resembling their training sets
but struggle on longer plans and fail on unseen domains; reference-plan reward
shaping raises performance only slightly \citep{huang-et-al-icaps2025}.
\citet{belcamino-et-al-arxiv2026} fine-tune Qwen3 1.7B on 40\,000 planner plans
from ten IPC domains, reaching 83\% performance on held-out tasks from those
domains but 0\% on two unseen domains even after GRPO with a graded validator
reward.
Unlike these models, ours never see reference plans, and their gains reach
tasks far larger than any training task. Iterative deployment
\citep{correa-et-al-arxiv2025b} also trains on a model's own valid plans by
fine-tuning each new generation on all valid plans found earlier, solving up to
five times as many held-out tasks after five generations. We instead use GRPO,
updating after every batch, and compare domain experts with a multi-domain
generalist.

\paragraph{Training on several domains.}
Reinforcement learning of LLMs on other reasoning domains shows that some
domains gain from training on others while others need their own data
\citep{cheng-et-al-arxiv2025}, and that combining domains can help some and
hurt others \citep{li-et-al-arxiv2025}. Distilling single-task policies into
one multi-task policy is an established way to consolidate reinforcement
learning agents \citep{rusu-et-al-iclr2016}, multi-task students can exceed
their single-task teachers \citep{clark-et-al-acl2019}, and recent LLM training
merges domain experts trained by reinforcement learning with multi-teacher
on-policy distillation \citep{xiaomi-arxiv2026}. In our setting, distillation improves on its teachers out-of-distribution and
on unseen domains while writing shorter completions than the GRPO generalist,
but falls short of joint GRPO out-of-distribution. Distillation is an
inexpensive consolidation step when experts already exist; otherwise, training
the generalist directly yields the stronger model.

\section{Conclusion}

We studied three reinforcement learning post-training recipes for LLM planning.
Our objective is to illustrate how these popular recipes impact planning
performance of LLMs. We analyzed the following recipes: per-domain
experts, a jointly trained generalist, and a multi-teacher
distilled generalist.

From our experimental results, we reach the following conclusions:

\begin{enumerate}
\item First, binary-reward GRPO improves the planning performance of LLMs beyond
  the training distribution across two model families, without requiring
  reference plans from classical planners. To the best of our knowledge, this is
  the most robust generalization to out-of-distribution tasks in any
  post-training study of LLMs for planning so far.

\item Second, how domains are combined during post-training shapes both
  generalization and reasoning behavior. Domain experts fit in-distribution
  tasks well when the base model provides enough initial signal, but decay on
  larger tasks and can regress below the base models on unseen domains.
  Training one generalist model roughly doubles out-of-distribution performance
  on both Gemma 4 E4B and Ministral 3 3B Reasoning, improves broadly per task,
  and transfers much better to unseen domains. Moreover, multi-teacher on-policy
  distillation isolates the role of shared weights: consolidating experts into
  one adapter acts as a multi-task regularizer that improves over its own
  teachers without RL, yet it inherits their flaws and captures only part of
  generalist model generalization. Each recipe therefore brings a clear trade-off:
  experts keep domains modular, MOPD unifies existing experts cheaply while
  preserving shorter traces, and joint GRPO generalizes furthest at the cost of
  modularity and potential early interference.
\end{enumerate}

Our findings also suggest three directions for future work. First, domains with
near-zero initial performance like Floortile remain out of reach for binary-reward
GRPO because mixed groups rarely form, even under multi-domain training.
Combining GRPO with curricula or minimal supervised bootstrapping could test
whether such domains become learnable. Second, Spanner's delayed rise under
joint training shows that shared updates can cause temporary interference when
domains favor different completion lengths, so adaptive domain sampling may
reduce that interference. Finally, it would be interesting to study a more
realistic scenario, where the generalist post-training recipes also include
non-planning benchmarks.

\newpage
\section*{Acknowledgments}

This research was partially supported by Canada's NSERC and the CIFAR AI Chairs
program. Andr\'{e}~G.~Pereira acknowledges support from FAPERGS with projects
\mbox{21/2551-0000741-9} and \mbox{25/2551-0002590-7}. This study was financed in part by
the \textit{Coordena\c{c}\~ao de Aperfei\c{c}oamento de Pessoal de N\'{i}vel
Superior -- Brasil} (CAPES) -- Finance Code~001.

\bibliographystyle{plainnat}
\bibliography{abbrv-short,literatur,additional,crossref-short}

\clearpage
\appendix
\renewcommand{\topfraction}{0.9}
\renewcommand{\dbltopfraction}{0.9}
\renewcommand{\textfraction}{0.05}
\renewcommand{\floatpagefraction}{0.8}
\renewcommand{\dblfloatpagefraction}{0.8}

\section{Setup Details}
\label{app:setup}

\begin{table}[t]
\centering
\small
\setlength{\tabcolsep}{3pt}
\begin{tabular}{@{}ll@{}}
\toprule
\multicolumn{2}{@{}l}{\emph{Training (GRPO)}}\\
Models & Gemma 4 E4B-it (thinking on);\\
 & Ministral-3-3B-Reasoning-2512\\
Adapter & LoRA, rank 16, $\alpha = 32$, dropout 0\\
Trainable parameters & 34.9 million (Gemma 4 E4B);\\
 & 24.7 million (Ministral 3 3B)\\
LoRA targets & q, k, v, o, gate, up, down\\
Learning rate & $2 \cdot 10^{-5}$, constant, 2 warm-up\\
KL coefficient $\beta$ & 0 (no reference model)\\
Loss & DAPO (token-level)\\
Gradient steps per batch & 1\\
Completions per prompt $G$ & 8\\
Prompts per update & 11 (Childsnack 14, Floortile 12);\\
 & 1 with small batches\\
Optimizer updates & 140--180 per expert;\\
 & 1\,358--1\,424 with small batches;\\
 & 1\,400 for the generalist\\
Temperature, top-$p$, top-$k$ & 1.0, 1.0, off\\
Max.\ completion length & 16\,384 tokens\\
Prompt budget & 4\,096 tokens (generalist 8\,192)\\
Epochs & 20 (experts continued to 30);\\
 & 14 with small batches (Spanner 16)\\
Precision & bf16, gradient checkpointing\\
Sampling & vLLM, colocated, 40\% memory\\
\midrule
\multicolumn{2}{@{}l}{\emph{Distillation (MOPD)}}\\
Student & new LoRA adapter, as above\\
Teachers & 7 experts after 30 epochs\\
Loss & reverse KL, full vocabulary\\
Samples per task \& epoch & 4\\
Samples per update & 88\\
Epochs, updates & 10, 310\\
Learning rate & $2 \cdot 10^{-5}$, constant, 2 warm-up\\
\midrule
\multicolumn{2}{@{}l}{\emph{Evaluation}}\\
Samples per task & 3\\
Temperature, top-$p$, top-$k$ & 1.0, 1.0, off\\
Max.\ completion length & \\
\quad in-distribution tasks & 16\,384\\
\quad out-of-distribution tasks & 32\,768\\
\bottomrule
\end{tabular}
\caption{Hyperparameters, shared by all models unless noted.}
\label{tab:hyper}
\end{table}

\paragraph{Prompt and scoring.}
The prompt is the instruction below, followed by the domain file and the
problem file in PDDL:
\begin{quote}
\small\ttfamily\raggedright
Return only a complete valid plan for this PDDL instance. The plan must be a
sequence of actions, one action per line, each written as "(action-name object1
object2 ...)". Even if the plan is very long, generate all actions needed to
satisfy the goal.\par\medskip
\textrm{\itshape$\langle$domain file$\rangle$}\par\medskip
\textrm{\itshape$\langle$problem file$\rangle$}
\end{quote}
We extract the plan from the answer that follows the reasoning trace, check
the number of arguments of each action against the domain, and run the plan
validator \val{} \citep{howey-long-icaps2003wscompetition}.

\paragraph{Training.}
We used TRL 1.15.0, transformers 5.17.0, PEFT 0.21.2, vLLM 0.31.0, and PyTorch
2.13.0. Samples come from a vLLM engine that shares the training GPUs. Because
the engine and the trained model can assign slightly different probabilities
to the same tokens, TRL reweights each token by the ratio of the two,
truncated from above. Each optimizer step covers all completions of the step's
prompts. In Floortile and Spanner, the number of prompts per step does not
divide the number of training tasks (97 and 89), so each epoch leaves out one
random task. The generalist makes 70 updates of 11 prompts per epoch, so each
epoch covers 770 of the 779 training tasks and leaves out about nine random
ones; over 20 epochs, it visits each task 19.8 times on average. Its larger
prompt budget changes nothing in training, since no training prompt is longer
than 4\,102 tokens. The generalist's run stopped at a time limit after 770
updates and resumed from its checkpoint, with its optimizer state.

We continued the experts from their epoch-20 adapters for epochs 21 to 30
(Blocksworld's in two runs, of 5 epochs each).
The ten epochs took 49.1 hours in total, including Blocksworld's earlier run of
epochs 21 to 25.

The experts with small batches use the settings of the other experts
except for one prompt per update, so an epoch of a domain with 99 training
tasks has 99 updates of 8 completions each. Training took 222.7 hours summed
across all eight domains (from 8.4 hours for Spanner to 51.0 hours for
Floortile), since each small-batch update waits for the slowest of only eight
completions.

\begin{table}[t]
\centering
\small
\setlength{\tabcolsep}{2.4pt}
\begin{tabular}{@{}lrrrrr@{}}
\toprule
& \multicolumn{3}{c}{8 experts} & Distilled & Generalist\\
\cmidrule(lr){2-4}
Epochs & 20 & 30 & 14 & 10 & 20\\
Batch & 88 & 88 & 8 & 88 & 88\\
\midrule
Tasks & 779 & 779 & 779 & 682 & 779\\
Samples & 124\,320 & 186\,480 & 88\,672 & 27\,280 & 123\,200\\
Updates & 1\,360 & 2\,040 & 11\,084 & 310 & 1\,400\\
\quad per model & 140--180 & 210--270 & $\approx$1\,390 & 310 & 1\,400\\
FLOPs ($10^{19}$) & \flopsSpecTotal{} & 5.93 & \flopsUpdTotal{} & $+$0.92 & \flopsGenTotal{}\\
\bottomrule
\end{tabular}
\caption{Training budgets on Gemma 4 E4B of the eight expert models together (after 20
and 30 epochs, and with small batches), the distilled generalist, and the
generalist. Batch: samples per update. The distilled generalist's costs come
on top of those of its teachers, the experts after 30 epochs.}
\label{tab:budget}
\end{table}

\paragraph{Training budgets.}
Table~\ref{tab:budget} compares the training budgets of all models. After 20
epochs, the eight experts together and the generalist have trained on the same
tasks, drawn about the same number of samples, and made about the same number of
updates, but the generalist makes all of its updates to one set of weights.
Each expert with small batches makes about as many updates as the generalist,
from 72\% of its samples. Equal numbers of samples do not mean equal compute,
because the models write completions of different lengths. We estimate training
compute as $10 \times 4.7 \cdot 10^{9}$ FLOPs per prompt or completion token
for Gemma 4 E4B and $10 \times 3.43 \cdot 10^{9}$ FLOPs per token for Ministral
3 3B Reasoning (without attention scores). On Gemma 4 E4B, after 30 epochs the
experts have used \flopsIsoDiff{} more training compute than the generalist
after 20; we use these 10 extra epochs only for the comparison at equal compute
and as the teachers of the distilled generalist. On Ministral 3 3B, the
20-epoch generalist uses $\mFlopsGenTotal{} \cdot 10^{19}$ FLOPs against
$\mFlopsSpecTotal{} \cdot 10^{19}$ for the eight 20-epoch experts ($7.25 \cdot
10^{19}$ vs.\ $8.38 \cdot 10^{19}$ including causal attention).

\paragraph{Distillation.}
We use TRL's \texttt{DistillationTrainer}: the seven teachers are frozen
adapters of the same base model, and the teacher of each prompt's domain scores
the student's completion for that prompt. TRL computes the student's reward for
logging only. The 10 epochs took 26 hours in two runs; the
second resumed from the trainer checkpoint after epoch 3, with the student's
weights and optimizer state.

\paragraph{Evaluation.}
We merge each adapter into the base weights before inference. The input
context is the completion limit plus a prompt budget of 4\,096 to 32\,768
tokens, set per test set. A few out-of-distribution prompts in Blocksworld and Childsnack
exceed their 4\,096-token budget, which lowers their completion limit to no
less than 31\,967 tokens; no sample reached it. We re-checked three IPC
reference plans per domain with \val{}; all were valid.

\section{Unseen Domains}
\label{app:unseen}

\begin{table*}[t]
\centering
\small
\setlength{\tabcolsep}{4.2pt}
\begin{tabular}{@{}l rrrrr @{\hspace{12pt}} rrrr@{}}
\toprule
& \multicolumn{5}{c}{Gemma 4 E4B} & \multicolumn{4}{c}{Ministral 3 3B Reasoning}\\
\cmidrule(r{12pt}){2-6}\cmidrule(l){7-10}
& & \multicolumn{2}{c}{\mExp{}} & & & & \multicolumn{2}{c}{\mExp{}} &\\
\cmidrule(lr){3-4}\cmidrule(lr){8-9}
Domain & \mBase{} & Avg. & Best & \mDist{} & \mGen{} & \mBase{} & Avg. & Best & \mGen{}\\
\midrule
\multicolumn{10}{@{}l}{\emph{\avgk{}}}\\
Dyeworks & 3 & 2 & 12 & \cellcolor{best}\textbf{20} & 8 & 0 & 3 & \cellcolor{best}\textbf{8} & \cellcolor{best}\textbf{8} \\
Eraseblock & 0 & 2 & 5 & \cellcolor{best}\textbf{8} & 3 & 2 & 1 & \cellcolor{best}\textbf{3} & 2 \\
Necklace & 5 & 5 & 8 & 7 & \cellcolor{best}\textbf{12} & 2 & 1 & 7 & \cellcolor{best}\textbf{8} \\
Oneway & 3 & 10 & 17 & 22 & \cellcolor{best}\textbf{37} & 3 & 9 & 15 & \cellcolor{best}\textbf{22} \\
Switchgrid & 0 & 0 & 2 & 2 & \cellcolor{best}\textbf{3} & 0 & 0 & 0 & 0 \\
\addlinespace[1pt]
All & 2 & 4 & 9 & 12 & \cellcolor{best}\textbf{13} & 1 & 3 & 7 & \cellcolor{best}\textbf{8} \\
\midrule
\multicolumn{10}{@{}l}{\emph{\passk{}}}\\
Dyeworks & 10 & 6 & 25 & \cellcolor{best}\textbf{45} & 25 & 0 & 7 & \cellcolor{best}\textbf{20} & \cellcolor{best}\textbf{20} \\
Eraseblock & 0 & 7 & 10 & \cellcolor{best}\textbf{20} & 10 & \cellcolor{best}\textbf{5} & 2 & \cellcolor{best}\textbf{5} & \cellcolor{best}\textbf{5} \\
Necklace & 15 & 11 & 20 & 10 & \cellcolor{best}\textbf{25} & 5 & 4 & \cellcolor{best}\textbf{20} & \cellcolor{best}\textbf{20} \\
Oneway & 10 & 22 & 40 & 35 & \cellcolor{best}\textbf{60} & 10 & 19 & 30 & \cellcolor{best}\textbf{45} \\
Switchgrid & 0 & 0 & 5 & 5 & \cellcolor{best}\textbf{10} & 0 & 0 & 0 & 0 \\
\addlinespace[1pt]
All & 7 & 9 & 20 & 23 & \cellcolor{best}\textbf{26} & 4 & 6 & 15 & \cellcolor{best}\textbf{18} \\
\bottomrule
\end{tabular}
\caption{Share of unseen-domain tasks solved, in percent (20 tasks per
domain, 100 in all): \mBase{}; \mExp{} averaged over the eight experts
(Avg.) and best expert per domain picked after testing (Best); \mDist{} (Gemma 4
E4B); and \mGen{}. Bold and shaded: best model per block.}
\label{tab:unseen}
\end{table*}

We created five new domains from scratch, each designed to differ from existing
IPC domains. Each domain has a seeded generator and 20 tasks of increasing
difficulty, and every task is solvable by construction. We calibrated the tasks
with Fast Downward \citep{helmert-jair2006}: A$^*$ search with LM-cut
\citep{helmert-domshlak-icaps2009} on STRIPS domains and greedy best-first
search with the FF heuristic \citep{hoffmann-nebel-jair2001} on ADL domains. Our
goal was that the first 5 tasks of each new domain could be solved within 30s,
and the rest would require longer. Some of the tasks are too hard for these
baseline planners as well. Table~\ref{tab:unseen} gives the results per domain
for all trained models..

\paragraph{Dyeworks (STRIPS).}
A dye works has a row of vats, each holding one dye, and cloths, each of one
color. The only action, \texttt{dip}, puts a cloth into a vat and changes
both: two static tables give the cloth's new color from its old color and
the dye, and the vat's new dye from its old dye and the cloth's color. The
goal prescribes colors for some cloths; the others serve only to change the
dyes. Because the tables are arbitrary, dips cannot be undone, and a wrong
order can make a goal color unreachable. The tasks have 7 to 14 cloths, 3
vats, 6 colors, and 5 dyes; optimal plans for p01 to p05 have 9 dips.

\paragraph{Eraseblock (STRIPS).}
A flash memory consists of blocks of three pages, and each page is free, holds
a live item, or is stale. Action \texttt{copy} moves a live item to a free
page and leaves its old page stale, \texttt{trim} discards an expendable item,
and \texttt{erase} frees all three pages of a block, but only if none of them
holds a live item. The goal places the persistent items on given pages. Every
copy uses up a free page, and only erasing a drained block makes new ones, so
a wrong order can leave no free page and no block to erase. The tasks have 5
to 14 blocks, 7 to 21 persistent items, and one free page at the start;
optimal plans for p01 to p05 have 14 to 17 actions.

\paragraph{Necklace (ADL).}
The task is to join all beads into one closed necklace. The only
action, \texttt{clasp}, makes one bead the successor of another; it applies
only to compatible pairs, given by a static directed graph, and only if the
first bead has no successor and the second no predecessor. Clasps cannot be
undone. The goal requires every bead to have a successor and to be reachable
from a start bead along the clasps, where reachability is a recursive derived
predicate, so the clasps must form a directed Hamiltonian cycle. The tasks
have 15 to 30 beads with three compatible successors each, and every plan has
one clasp per bead.

\paragraph{Oneway (ADL).}
Every street of a road network must become one-way. Actions
\texttt{orient-fwd} and \texttt{orient-bwd} fix the direction of a street for
good. The goal requires every street to be oriented, three pairs of
intersections to stay connected by a route, and twelve other pairs to be
disconnected; reachability is a recursive derived predicate, and the
disconnected pairs are negated goals on it. The tasks have 15 to 30
intersections. In p01 to p05, the network has 19 streets, so every plan has 19
actions.

\paragraph{Switchgrid (STRIPS).}
The task is to turn a black-and-white image on a grid into a target image with
the same number of black cells in each row and each column. The only action,
\texttt{switch}, picks two rows and two columns whose four shared cells form a
checkerboard and flips it, which keeps every row and column count. Each switch
changes four cells at once, so fixing some cells disturbs others. The grids
range from $7 \times 7$ to $15 \times 15$ cells; optimal plans for p01 to p05
have 5 or 6 switches.

\section{Further Results}
\label{app:results}

Table~\ref{tab:split-pass} gives the results of Table~\ref{tab:split} in
\passk{} for both models. On Ministral 3 3B Reasoning, intermediate checkpoints
of \mGen{} solve 36\% (\avgk{}; 49\% \passk{}) of all 480 test tasks after 5
epochs and \mPctAllGenEpTen{} (61\% \passk{}) after 10 epochs, reaching
\mPctAllGen{} (\mPctAllPassGen{} \passk{}) at epoch 20 against \mPctAllGRPO{}
(\mPctAllPassGRPO{} \passk{}) for \mExp{}. Figure~\ref{fig:results} shows the
Gemma 4 E4B experts after 10 and 20 epochs, and Figure~\ref{fig:outcomes} shows
the outcome of their test samples.

As a reference point, Table~\ref{tab:lama} gives the share of our test tasks
that the classical planner LAMA \citep{richter-westphal-jair2010} solved in the
competition, from its report \citep{seipp-segovia-web2023}. LAMA needs no
training and ran once per task, on one CPU core with 30 minutes and 8 GiB of
memory; it solved \pctInLama{} of the in-distribution and \pctOutLama{} of the
out-of-distribution test tasks.

\begin{table*}[t]
\centering
\small
\setlength{\tabcolsep}{3.4pt}
\begin{tabular}{@{}l rrr rrr @{\hspace{14pt}} rrr rrr@{}}
\toprule
& \multicolumn{6}{c@{\hspace{14pt}}}{Gemma 4 E4B} & \multicolumn{6}{c@{}}{Ministral 3 3B Reasoning}\\
\cmidrule(lr{14pt}){2-7}\cmidrule(l){8-13}
& \multicolumn{3}{c}{In-distribution} & \multicolumn{3}{c@{\hspace{14pt}}}{Out-of-distribution} & \multicolumn{3}{c}{In-distribution} & \multicolumn{3}{c@{}}{Out-of-distribution}\\
\cmidrule(lr){2-4}\cmidrule(lr{14pt}){5-7}\cmidrule(lr){8-10}\cmidrule(l){11-13}
Domain & \mBase{} & \mExp{} & \mGen{} & \mBase{} & \mExp{} & \mGen{} & \mBase{} & \mExp{} & \mGen{} & \mBase{} & \mExp{} & \mGen{}\\
\midrule
Blocksworld & 20 & \cellcolor{best}\textbf{100} & \cellcolor{best}\textbf{100} & 0 & 13 & \cellcolor{best}\textbf{60} & 0 & 7 & \cellcolor{best}\textbf{97} & 0 & 0 & \cellcolor{best}\textbf{20} \\
Childsnack & 87 & \cellcolor{best}\textbf{100} & \cellcolor{best}\textbf{100} & 20 & 63 & \cellcolor{best}\textbf{87} & 53 & \cellcolor{best}\textbf{100} & \cellcolor{best}\textbf{100} & 0 & 30 & \cellcolor{best}\textbf{60} \\
Ferry & 77 & \cellcolor{best}\textbf{100} & \cellcolor{best}\textbf{100} & 10 & 80 & \cellcolor{best}\textbf{90} & 60 & \cellcolor{best}\textbf{100} & \cellcolor{best}\textbf{100} & 7 & 63 & \cellcolor{best}\textbf{97} \\
Floortile & 0 & 0 & 0 & 0 & 0 & 0 & 0 & 0 & \cellcolor{best}\textbf{17} & 0 & 0 & 0 \\
Miconic & 100 & 100 & 100 & 0 & 17 & \cellcolor{best}\textbf{100} & 70 & \cellcolor{best}\textbf{100} & \cellcolor{best}\textbf{100} & 3 & 83 & \cellcolor{best}\textbf{100} \\
Satellite & 37 & 83 & \cellcolor{best}\textbf{87} & 7 & 13 & \cellcolor{best}\textbf{17} & 40 & 57 & \cellcolor{best}\textbf{100} & 3 & 3 & \cellcolor{best}\textbf{70} \\
Spanner & 20 & \cellcolor{best}\textbf{100} & \cellcolor{best}\textbf{100} & 0 & 63 & \cellcolor{best}\textbf{100} & 27 & \cellcolor{best}\textbf{100} & \cellcolor{best}\textbf{100} & 0 & 77 & \cellcolor{best}\textbf{93} \\
Transport & 7 & 97 & \cellcolor{best}\textbf{100} & 0 & 43 & \cellcolor{best}\textbf{50} & 20 & 87 & \cellcolor{best}\textbf{97} & 0 & 17 & \cellcolor{best}\textbf{37} \\
\midrule
All domains & 43 & 85 & \cellcolor{best}\textbf{86} & 5 & 37 & \cellcolor{best}\textbf{63} & 34 & 69 & \cellcolor{best}\textbf{89} & 2 & 34 & \cellcolor{best}\textbf{60} \\
\bottomrule
\end{tabular}
\caption{Share of test tasks solved (\passk{}, in percent) per domain and
test set: 30 tasks per domain and set, for the base model (\mBase{}), domain
experts (\mExp{}), and jointly trained generalist (\mGen{}), each trained for
20 epochs of GRPO on the same tasks. Bold and shaded: best model in each group.}
\label{tab:split-pass}
\end{table*}

\begin{table}[t]
\centering
\small
\begin{tabular}{@{}l rrr@{}}
\toprule
Domain & In-dist. & Out-of-dist. & All\\
\midrule
Blocksworld & 100 & 90 & 95 \\
Childsnack & 97 & 17 & 57 \\
Ferry & 100 & 100 & 100 \\
Floortile & 40 & 0 & 20 \\
Miconic & 100 & 100 & 100 \\
Satellite & 100 & 100 & 100 \\
Spanner & 100 & 0 & 50 \\
Transport & 100 & 100 & 100 \\
\midrule
All domains & 92 & 63 & 78 \\
\bottomrule
\end{tabular}
\caption{Reference: share of our test tasks, in percent, that the classical
planner LAMA solved in the IPC 2023 Learning Track, with one run of at most 30
minutes and 8 GiB per task. Table~\ref{tab:split} gives our models.}
\label{tab:lama}
\end{table}

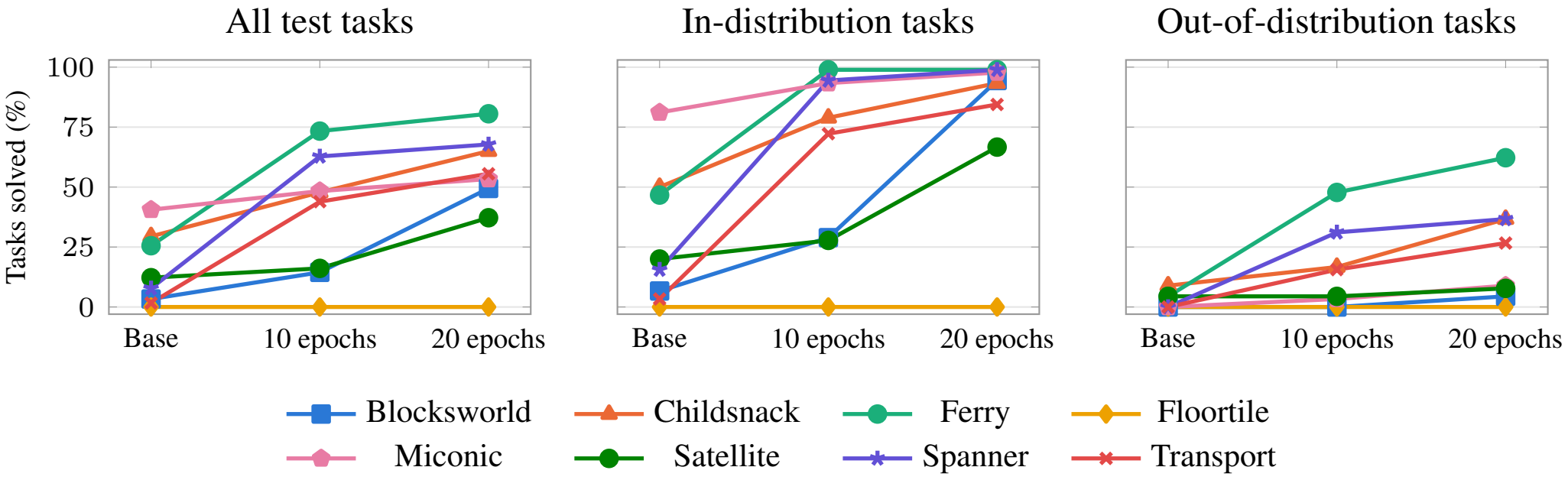
\begin{figure}[t]
\centering
\begin{tikzpicture}
\begin{groupplot}[
  group style={group size=3 by 1, horizontal sep=0.75cm,
               yticklabels at=edge left, ylabels at=edge left},
  scale only axis, width=3.65cm, height=2.2cm,
  xmin=-0.25, xmax=2.25, xtick={0,1,2}, xticklabels={Base, 10 epochs, 20 epochs},
  unbounded coords=jump,
  tick label style={font=\scriptsize}, title style={font=\small, yshift=-3pt},
  ylabel style={font=\scriptsize}, ylabel shift=-3pt,
  major tick length=2pt, tick style={black!40}, axis line style={black!40},
  ymajorgrids, grid style={black!10},
  every axis plot/.append style={line width=1pt, mark size=1.9pt, line join=round},
]
\nextgroupplot[title={All test tasks}, ylabel={Tasks solved (\%)},
  ymin=-3, ymax=103, ytick={0,25,50,75,100},
  legend to name=domlegend, legend columns=4,
  legend style={draw=none, font=\footnotesize, /tikz/every even column/.append style={column sep=8pt}}]
\addplot[dom Blocksworld] coordinates {(0,3.333) (1,14.450) (2,49.433)};
\addlegendentry{Blocksworld}
\addplot[dom Childsnack] coordinates {(0,29.450) (1,47.783) (2,65.000)};
\addlegendentry{Childsnack}
\addplot[dom Ferry] coordinates {(0,25.550) (1,73.333) (2,80.567)};
\addlegendentry{Ferry}
\addplot[dom Floortile] coordinates {(0,0.000) (1,0.000) (2,0.000)};
\addlegendentry{Floortile}
\addplot[dom Miconic] coordinates {(0,40.550) (1,48.333) (2,53.333)};
\addlegendentry{Miconic}
\addplot[dom Satellite] coordinates {(0,12.217) (1,16.100) (2,37.217)};
\addlegendentry{Satellite}
\addplot[dom Spanner] coordinates {(0,7.783) (1,62.767) (2,67.783)};
\addlegendentry{Spanner}
\addplot[dom Transport] coordinates {(0,1.667) (1,43.900) (2,55.550)};
\addlegendentry{Transport}
\nextgroupplot[title={In-distribution tasks},
  ymin=-3, ymax=103, ytick={0,25,50,75,100}]
\addplot[dom Blocksworld] coordinates {(0,6.667) (1,28.900) (2,94.433)};
\addplot[dom Childsnack] coordinates {(0,50.000) (1,78.900) (2,93.333)};
\addplot[dom Ferry] coordinates {(0,46.667) (1,98.900) (2,98.900)};
\addplot[dom Floortile] coordinates {(0,0.000) (1,0.000) (2,0.000)};
\addplot[dom Miconic] coordinates {(0,81.100) (1,93.333) (2,97.767)};
\addplot[dom Satellite] coordinates {(0,20.000) (1,27.767) (2,66.667)};
\addplot[dom Spanner] coordinates {(0,15.567) (1,94.433) (2,98.900)};
\addplot[dom Transport] coordinates {(0,3.333) (1,72.233) (2,84.433)};
\nextgroupplot[title={Out-of-distribution tasks},
  ymin=-3, ymax=103, ytick={0,25,50,75,100}]
\addplot[dom Blocksworld] coordinates {(0,0.000) (1,0.000) (2,4.433)};
\addplot[dom Childsnack] coordinates {(0,8.900) (1,16.667) (2,36.667)};
\addplot[dom Ferry] coordinates {(0,4.433) (1,47.767) (2,62.233)};
\addplot[dom Floortile] coordinates {(0,0.000) (1,0.000) (2,0.000)};
\addplot[dom Miconic] coordinates {(0,0.000) (1,3.333) (2,8.900)};
\addplot[dom Satellite] coordinates {(0,4.433) (1,4.433) (2,7.767)};
\addplot[dom Spanner] coordinates {(0,0.000) (1,31.100) (2,36.667)};
\addplot[dom Transport] coordinates {(0,0.000) (1,15.567) (2,26.667)};
\end{groupplot}
\end{tikzpicture}\\[3pt]
\ref{domlegend}
\caption{Share of test tasks solved (\avgk{}) on Gemma 4 E4B by the base model and by the
expert models after 10 and 20 epochs of GRPO.}
\label{fig:results}
\end{figure}
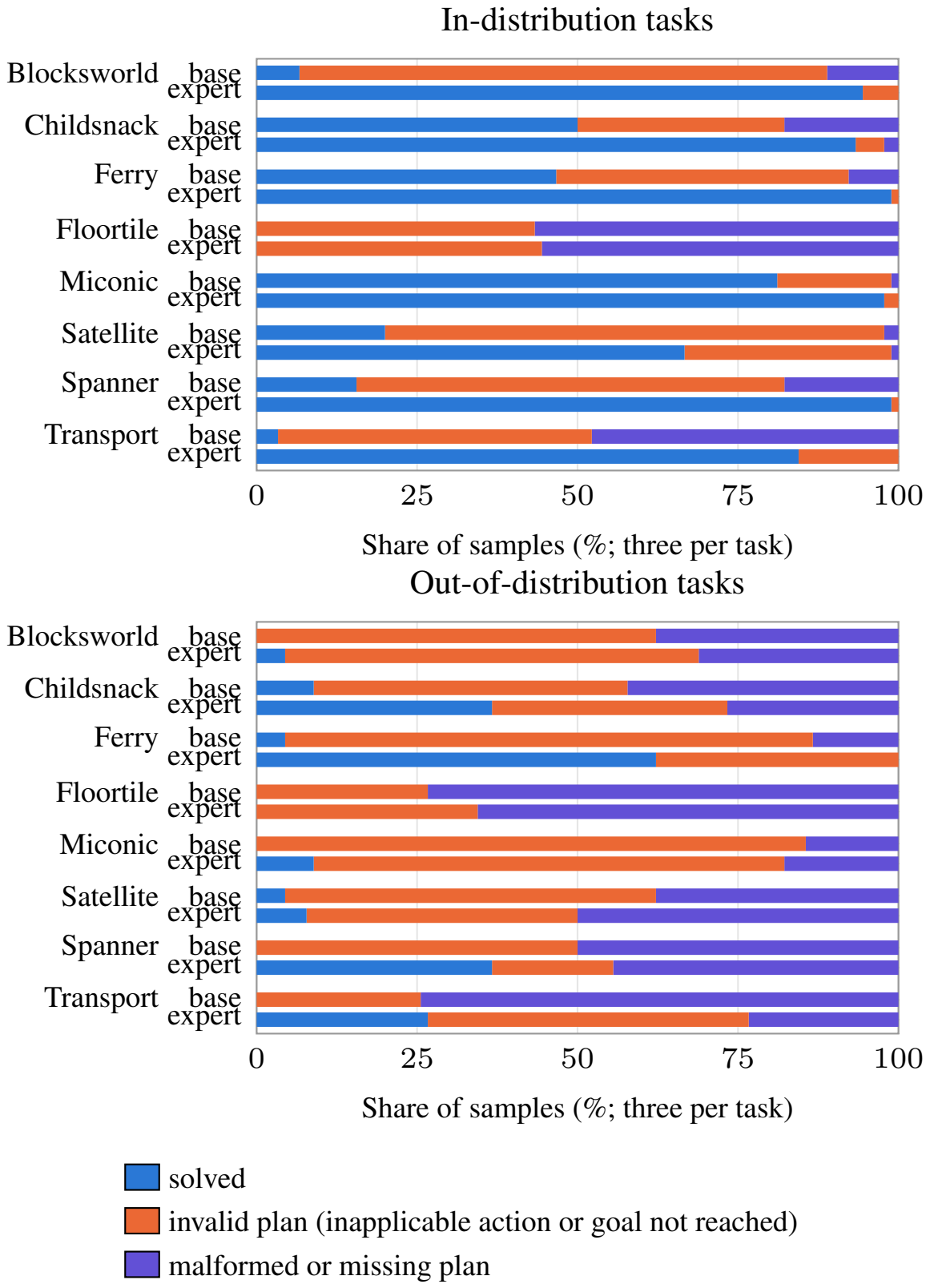
\begin{figure}[t]
\centering
\begin{tikzpicture}
\begin{groupplot}[
  group style={group size=1 by 2, vertical sep=1.25cm},
  scale only axis, width=5.3cm, height=3.4cm,
  xbar stacked, /pgf/bar width=3.4pt, y dir=reverse,
  xmin=0, xmax=100, xtick={0,25,50,75,100}, xlabel={Share of samples (\%; three per task)},
  tick label style={font=\scriptsize}, title style={font=\footnotesize, yshift=-3pt},
  xlabel style={font=\scriptsize},
  major tick length=0pt, axis line style={black!40},
  xmajorgrids, grid style={black!10}, axis on top=false,
]
\nextgroupplot[title={In-distribution tasks}, ytick={0.0,1.0,2.6,3.6,5.2,6.2,7.8,8.8,10.4,11.4,13.0,14.0,15.6,16.6,18.2,19.2}, yticklabels={Blocksworld\quad base,expert,Childsnack\quad base,expert,Ferry\quad base,expert,Floortile\quad base,expert,Miconic\quad base,expert,Satellite\quad base,expert,Spanner\quad base,expert,Transport\quad base,expert}, ymin=-0.7, ymax=19.9, legend to name=outlegend, legend columns=1, legend style={draw=none, font=\scriptsize, cells={anchor=west}}]
\addplot[fill=outSolved, draw=none] coordinates {(6.67,0) (94.44,1) (50.00,2.6) (93.33,3.6) (46.67,5.199999999999999) (98.89,6.199999999999999) (0.00,7.799999999999999) (0.00,8.799999999999999) (81.11,10.399999999999999) (97.78,11.399999999999999) (20.00,12.999999999999998) (66.67,13.999999999999998) (15.56,15.599999999999998) (98.89,16.599999999999998) (3.33,18.2) (84.44,19.2)};
\addlegendentry{solved}
\addplot[fill=outInvalid, draw=none] coordinates {(82.22,0) (5.56,1) (32.22,2.6) (4.44,3.6) (45.56,5.199999999999999) (1.11,6.199999999999999) (43.33,7.799999999999999) (44.44,8.799999999999999) (17.78,10.399999999999999) (2.22,11.399999999999999) (77.78,12.999999999999998) (32.22,13.999999999999998) (66.67,15.599999999999998) (1.11,16.599999999999998) (48.89,18.2) (15.56,19.2)};
\addlegendentry{invalid plan (inapplicable action or goal not reached)}
\addplot[fill=outMalformed, draw=none] coordinates {(11.11,0) (0.00,1) (17.78,2.6) (2.22,3.6) (7.78,5.199999999999999) (0.00,6.199999999999999) (56.67,7.799999999999999) (55.56,8.799999999999999) (1.11,10.399999999999999) (0.00,11.399999999999999) (2.22,12.999999999999998) (1.11,13.999999999999998) (17.78,15.599999999999998) (0.00,16.599999999999998) (47.78,18.2) (0.00,19.2)};
\addlegendentry{malformed or missing plan}
\nextgroupplot[title={Out-of-distribution tasks}, ytick={0.0,1.0,2.6,3.6,5.2,6.2,7.8,8.8,10.4,11.4,13.0,14.0,15.6,16.6,18.2,19.2}, yticklabels={Blocksworld\quad base,expert,Childsnack\quad base,expert,Ferry\quad base,expert,Floortile\quad base,expert,Miconic\quad base,expert,Satellite\quad base,expert,Spanner\quad base,expert,Transport\quad base,expert}, ymin=-0.7, ymax=19.9]
\addplot[fill=outSolved, draw=none] coordinates {(0.00,0) (4.44,1) (8.89,2.6) (36.67,3.6) (4.44,5.199999999999999) (62.22,6.199999999999999) (0.00,7.799999999999999) (0.00,8.799999999999999) (0.00,10.399999999999999) (8.89,11.399999999999999) (4.44,12.999999999999998) (7.78,13.999999999999998) (0.00,15.599999999999998) (36.67,16.599999999999998) (0.00,18.2) (26.67,19.2)};
\addplot[fill=outInvalid, draw=none] coordinates {(62.22,0) (64.44,1) (48.89,2.6) (36.67,3.6) (82.22,5.199999999999999) (37.78,6.199999999999999) (26.67,7.799999999999999) (34.44,8.799999999999999) (85.56,10.399999999999999) (73.33,11.399999999999999) (57.78,12.999999999999998) (42.22,13.999999999999998) (50.00,15.599999999999998) (18.89,16.599999999999998) (25.56,18.2) (50.00,19.2)};
\addplot[fill=outMalformed, draw=none] coordinates {(37.78,0) (31.11,1) (42.22,2.6) (26.67,3.6) (13.33,5.199999999999999) (0.00,6.199999999999999) (73.33,7.799999999999999) (65.56,8.799999999999999) (14.44,10.399999999999999) (17.78,11.399999999999999) (37.78,12.999999999999998) (50.00,13.999999999999998) (50.00,15.599999999999998) (44.44,16.599999999999998) (74.44,18.2) (23.33,19.2)};
\end{groupplot}
\end{tikzpicture}\\[2pt]
\ref{outlegend}
\caption{Outcome of every test sample of the Gemma 4 E4B base model and expert models.
Malformed plans use an unknown action, a wrong number of arguments, or an
object that the task does not have.}
\label{fig:outcomes}
\end{figure}

\end{document}